\documentclass[letterpaper]{article} 
\usepackage{aaai2027}  
\usepackage[hyphens]{url}  
\usepackage{graphicx} 
\usepackage{natbib}  
\usepackage{caption} 
\usepackage{amsmath}
\usepackage{amssymb}
\usepackage{booktabs}
\usepackage{multirow}
\usepackage{tabularx}
\usepackage{array}
\usepackage{threeparttable}
\usepackage{algorithm}
\usepackage{algorithmic}

\title{DAG-KBQA: Generating and Retrieving Logical Forms for Knowledge Base Question Answering via Directed Acyclic Graph Topology}
\author{
    Xiaopeng Li\textsuperscript{\rm 1},
    Kunpeng Du\textsuperscript{\rm 1},
    Jishu Wang\textsuperscript{\rm 2,3},
    Yuhang Zheng\textsuperscript{\rm 4},
    Shaoheng Xie\textsuperscript{\rm 4},
    Xuan Zhang\textsuperscript{\rm 4,5}\corresponding
}
\affiliations{
    \textsuperscript{\rm 1}School of Information Science and Engineering, Yunnan University, Kunming, China\\
    \textsuperscript{\rm 2}School of Information Science and Technology, Yunnan Normal University, Kunming, China\\
    \textsuperscript{\rm 3}Yunnan Key Laboratory of Digital Intelligence Supervision and Governance, Yunnan Normal University, Kunming, China\\
    \textsuperscript{\rm 4}School of Software and Artificial Intelligence, Yunnan University, Kunming, China\\
    \textsuperscript{\rm 5}Yunnan Key Laboratory of Software Engineering, Kunming, China\\
    xiaopengl@itc.ynu.edu.cn, zhxuan@ynu.edu.cn\textsuperscript{*}
}

\begin{document}

\maketitle

\begin{abstract}
Knowledge Base Question Answering (KBQA) increasingly relies on Large Language Models (LLMs) to generate executable logical forms (LFs), yet existing semantic parsing pipelines still treat LFs largely as flat token sequences and retrieve relations through broad global searches. This mismatch weakens complex LF generation and creates large, noisy retrieval spaces. We propose DAG-KBQA, a topology-aware framework that exploits the intrinsic Directed Acyclic Graph (DAG) structure of LFs for both generation and retrieval. DAG-Guided LF Generation decomposes semantic parsing into source node identification and LF structure construction under unified instruction tuning, reducing the burden of generating nested logic in a single sequence. DAG-Guided LF Retrieval then grounds relations by traversing the generated LF topology and restricting each retrieval step to local 1-hop neighborhoods, replacing global combinatorial search with structure-constrained exploration. Experiments on WebQSP and CWQ show that DAG-KBQA achieves state-of-the-art performance in both F1 and Accuracy. Further plug-and-play evaluation shows that the LF retrieval module can be integrated into existing semantic parsing methods and substantially accelerate their retrieval stage.
\end{abstract}

\begin{links}
    \link{Code and Appendix}{https://github.com/YNU-ZhangGroup/DAG-KBQA}
\end{links}

\section{Introduction}
Knowledge Base Question Answering (KBQA) answers natural language questions over large-scale Knowledge Bases (KBs), such as Freebase \cite{bollacker2008freebase}, DBpedia \cite{auer2007dbpedia}, and Wikidata \cite{vrandevcic2014wikidata}. Among the two major KBQA paradigms, Information Retrieval-based (IR-based) methods retrieve facts, paths, or subgraphs from the KB \cite{sun2019pullnet,he2021improving,zhang2022subgraph,oguz2022unik,jiang2023unikgqa}, while Semantic Parsing-based (SP-based) methods translate a question into an executable Logical Form (LF) or SPARQL query \cite{lan2020query,das2021case,ye2022rng,Shu2022TIARAMR,xie2022unifiedskg,perez2009semantics}. Large Language Models (LLMs) have recently made SP-based KBQA more competitive by directly generating LF skeletons before grounding them against the KB. In particular, ChatKBQA \cite{luo2024chatkbqa} introduced the Generate-then-Retrieve paradigm for fine-tuned LLM-based semantic parsing, and subsequent methods improve it through graph constraints, retrieval augmentation, validation, and semantic decomposition \cite{feng2025rgr,xu2025harnessing,tian2025grv,bu2025kaede}. Despite this progress, LLM-based SP systems still generate and ground LFs in ways that do not fully match their underlying structure.
\begin{figure}[t]
  \centering
  \includegraphics[width=1\linewidth]{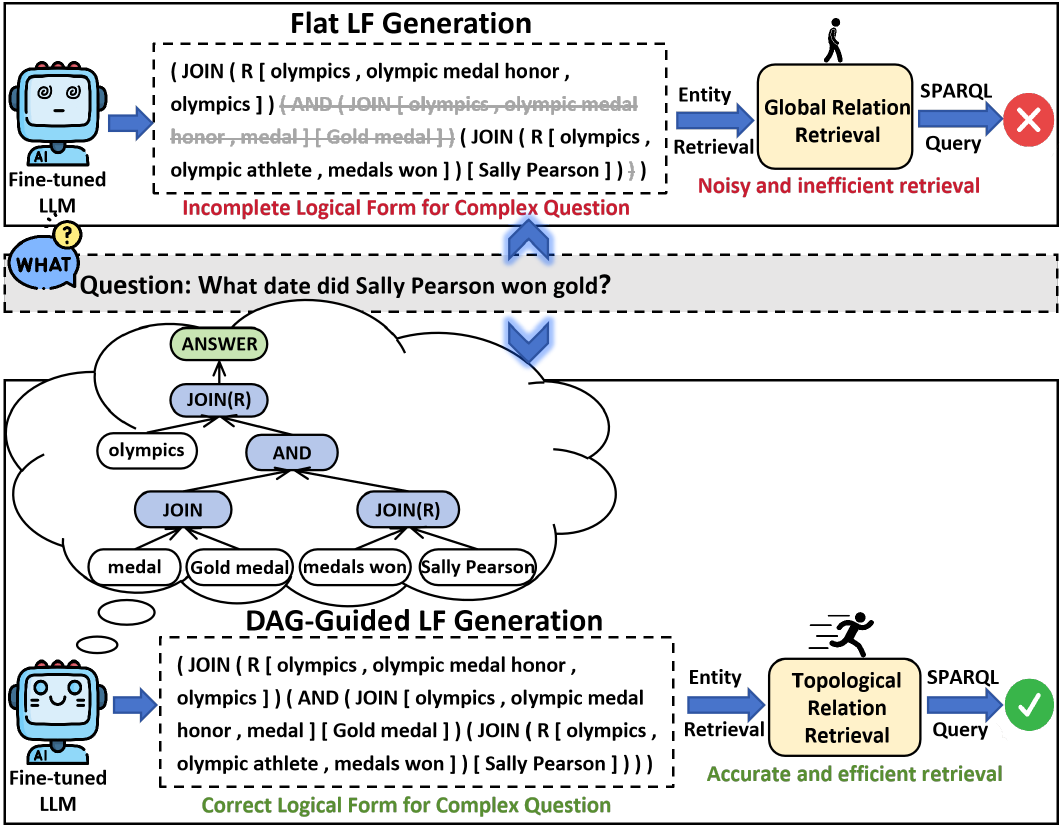}
  \caption{Comparison with prior LLM-based SP methods.}
  \label{fig:challenge}
\end{figure}

As illustrated in Figure~\ref{fig:challenge}, this mismatch appears in both LF generation and relation retrieval. First, mainstream LLM-based SP methods cast LF generation as a flat token sequence problem. However, an executable LF is not merely a string: its operators, entities, and intermediate variables form nested dependencies whose execution order can be represented as a Directed Acyclic Graph (DAG). Flattening this structure forces the model to learn semantic interpretation and structural planning simultaneously, making it difficult to preserve valid dependencies for multi-hop and multi-entity questions. The resulting LFs can be semantically plausible but structurally incomplete, leading to execution failures. Second, after an LF skeleton is generated, relation grounding is still commonly handled by broad multi-hop retrieval and exhaustive Cartesian product enumeration over candidate relations \cite{luo2024chatkbqa,feng2025rgr,xu2025harnessing,bu2025kaede}. Such global retrieval introduces many irrelevant candidates and becomes increasingly expensive as the number of reasoning steps grows. These observations suggest a simple but underused view: the topology of an LF should guide both how the LF is generated and how its relations are grounded. We propose DAG-KBQA, a topology-aware framework that exploits the intrinsic DAG structure of LFs throughout the semantic parsing pipeline. On the generation side, DAG-Guided LF Generation decomposes semantic parsing into LF Source Node Identification and LF Structure Construction, and jointly trains both stages through unified instruction tuning \cite{wei2022finetuned}. This decomposition separates the discovery of executable starting points from the construction of topological dependencies, reducing the burden of producing a complete nested LF in a single sequence. On the retrieval side, DAG-Guided LF Retrieval grounds relations by traversing the LF topology and restricting each step to the local 1-hop neighborhood of the current DAG node, replacing global combinatorial search with structure-constrained retrieval.

We evaluate DAG-KBQA on WebQSP and CWQ against representative IR-based and SP-based KBQA baselines. The results show that DAG-KBQA achieves state-of-the-art performance in both F1 and Accuracy. Ablation and fine-grained analyses further verify the benefits of exploiting LF topology for complex questions. In addition, plug-and-play evaluation shows that DAG-Guided LF Retrieval can be integrated into existing semantic parsing methods and substantially accelerate their retrieval stage. Our main contributions can be summarized as follows:
\begin{enumerate}
    \item We propose DAG-KBQA, a topology-aware semantic parsing framework that exploits the intrinsic DAG topology of LFs as a unified structural signal for both LF generation and relation retrieval.
    \item We propose DAG-Guided LF Generation, which jointly learns LF Source Node Identification and LF Structure Construction through unified instruction tuning to improve LF generation for complex questions.
    \item We design DAG-Guided LF Retrieval, which replaces global relation enumeration with local relation grounding along topological order. By filtering noise from invalid relation candidates, it improves LF correctness while substantially reducing retrieval time.
    \item Extensive experiments on WebQSP and CWQ demonstrate that DAG-KBQA achieves state-of-the-art performance in F1 and Accuracy. Plug-and-play evaluation further shows that DAG-Guided LF Retrieval can be integrated into existing semantic parsing methods as a standalone module and greatly reduces their retrieval time.
\end{enumerate}

\section{Related Work}
\subsection{Information Retrieval-based KBQA}
Information Retrieval-based (IR-based) KBQA retrieves answer-supporting triples, paths, or subgraphs from a KB and reasons over the collected evidence. Earlier neural methods model graph traversal, intermediate reasoning, continuous graph operations, or textualized-triple retrieval \cite{shi2021transfernet,he2021improving,sen2021expanding,oguz2022unik,jiang2023unikgqa}. Recent LLM-based IR methods further use LLMs to plan relation paths, conduct iterative graph exploration, or reason over retrieved subgraphs with graph constraints \cite{luo2024reasoning,sun2024think,mavromatis2025gnn,sui2025fidelis,luo2025graphconstrained}. We discuss this line as an IR-based comparison group in KBQA; unlike SP-based methods, it generally predicts answers from retrieved evidence rather than generating executable LFs.

\subsection{Semantic Parsing-based KBQA}
Semantic Parsing-based (SP-based) KBQA maps a question into an executable LF, making structural correctness central to final answer accuracy. Before LLMs, SP-based methods improved LF construction through path ranking, candidate entity and relation retrieval, hierarchical query outlines, schema or textual-fact retrieval, incremental LF assembly, and compositional program transfer \cite{ye2022rng,hu2022logical,chen2022outlining,Shu2022TIARAMR,yu2023decaf,zhang2023fc,cao2022program}. These methods highlight the importance of structure, but many of them still rely on retrieval before or during generation, allowing retrieval noise to affect LF construction.

LLM-based SP methods strengthen generative semantic parsing through few-shot question-LF prompting, graph-enhanced prompting, fine-tuning, and Generate-then-Retrieve pipelines \cite{li2023few,nie2024code,tian2024augmenting,wang2024no,luo2024chatkbqa}. Recent work further improves this paradigm with KG-fact constraints and adaptive retrieval \cite{feng2025rgr,xu2025harnessing}, structure-aware validation and graph correction \cite{tian2025grv,zhao2025correcting}, semantic decomposition \cite{bu2025kaede}, and rule-guided or modular reasoning \cite{zhang2025rule,zhang2026enhancing}. These methods mainly optimize LF generation or grounding from semantic, knowledge-augmentation, validation, correction, rule-guidance, or decomposition perspectives. DAG-KBQA instead uses the intrinsic topological execution dependencies of LFs as an explicit signal: it decomposes LF generation according to DAG structure and grounds relations along topological order, thereby filtering invalid relation candidates while reducing retrieval time.

\section{Preliminaries}
\subsection{Knowledge Base}
We formalize a Knowledge Base (KB) as an RDF graph $\mathcal{K} = \{ (s, r, o) \mid s \in \mathcal{E}, r \in \mathcal{R}, o \in \mathcal{E}\cup\mathcal{D} \}$, where $\mathcal{E}$, $\mathcal{R}$, and $\mathcal{D}$ denote entities, relations, and literals. Each entity has a unique ID and a natural language label, each relation $r$ denotes a predicate that links a subject entity $s$ to an object $o$, and each literal represents a value such as a number, date, or string. Following previous works \cite{bu2025kaede,luo2025graphconstrained,zhang2026enhancing}, we assume that entities mentioned in the question have been linked to their corresponding KB nodes.

\subsection{Logical Form and S-expression}
A Logical Form (LF) is an executable structured representation of a natural language question. Following SP-based KBQA work \cite{luo2024chatkbqa,gu2021beyond}, we use S-expressions as intermediate LFs and convert them into SPARQL queries for KB execution. An S-expression is a nested composition of operators and arguments: \texttt{JOIN} projects through a relation, \texttt{AND} intersects entity sets, and operators such as \texttt{ARGMAX}, \texttt{ARGMIN}, and comparison operators express numeric or temporal constraints. Detailed operator definitions are provided in Appendix A.

\subsection{DAG-based LF Topology}
Although an S-expression is serialized as a token sequence, its sub-LFs expose execution dependencies. We represent an LF $L$ as a DAG $\mathcal{G}_L=(\mathcal{V}_L,\mathcal{E}_L)$, where $\mathcal{V}_L$ and $\mathcal{E}_L$ denote the node and edge sets, respectively. Each node $v\in\mathcal{V}_L$ represents an atomic sub-LF, in which dependent sub-LFs are represented by the outputs of its predecessor nodes. We partition $\mathcal{V}_L$ into relation-bearing nodes $\mathcal{V}_{\mathrm{rel}}$ and intersection nodes $\mathcal{V}_{\cap}$. A relation-bearing node contains an operator with a relation argument, whereas an intersection node corresponds to the \texttt{AND} operator, contains no relation, and intersects the entity-set outputs of its predecessor nodes. Each directed edge $(u,v)\in\mathcal{E}_L$ indicates that the output entity set of $u$ is consumed by $v$.

We define \textbf{Source Nodes} as nodes with in-degree zero. These nodes directly contain the natural language labels of the entities mentioned in the question and provide the initial semantic anchors for constructing the complete LF. In our generation pipeline, identical source nodes are merged, and their output entity sets can be used by multiple downstream dependent nodes, yielding a DAG topology. A topological ordering of $\mathcal{G}_L$ therefore gives a dependency-respecting execution path from source nodes to the final answer node. This topological view is the structural basis for both DAG-Guided LF Generation and DAG-Guided LF Retrieval. An example of DAG topology is included in Appendix B.

\section{Method}
\begin{figure*}[t]
  \centering
  \includegraphics[width=0.8\linewidth]{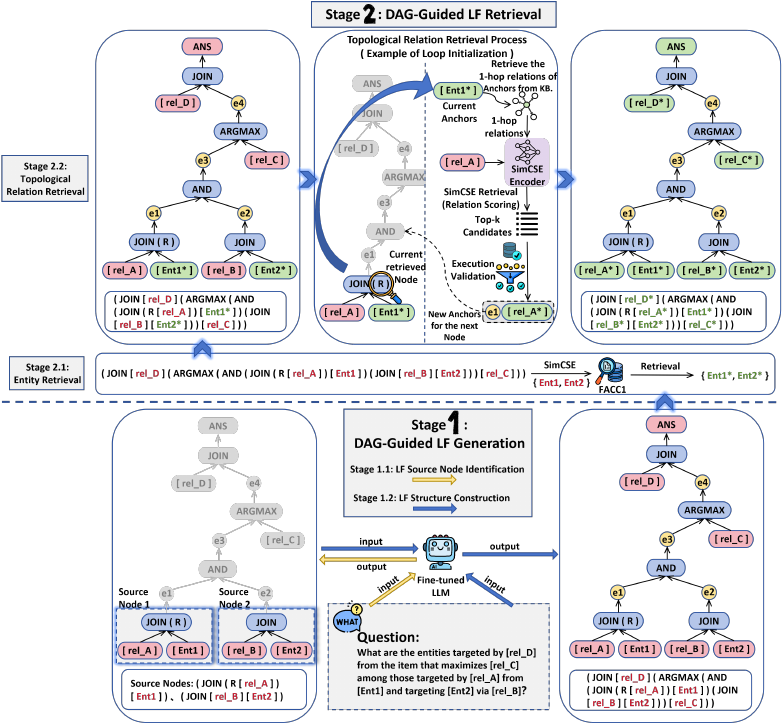}
  \caption{Overview of the DAG-KBQA framework. Rel and Ent denote relations and entities, respectively, and ANS denotes the final answer. Red and green indicate elements before and after retrieval, respectively, while blue indicates logical operators.}
  \label{fig:overview}
\end{figure*}
In this section, we present the proposed DAG-KBQA framework illustrated in Figure~\ref{fig:overview}. Given a question $Q$, DAG-KBQA first uses DAG-Guided LF Generation to produce a beam of candidate LFs, and then applies DAG-Guided LF Retrieval to ground the generated entities and relations. The generation module uses LF source nodes as intermediate structural targets, while the retrieval module uses the generated DAG topology to replace global relation enumeration with local relation grounding.

\subsection{DAG-Guided LF Generation}
Let $p_\theta$ denote the LLM used for semantic parsing. Existing LLM-based SP methods commonly train the model to generate an LF directly from the question:
\begin{equation}
    \hat{L}_{\text{flat}} = \operatorname*{argmax}_{L} p_\theta(L \mid Q).
\end{equation}
This flat objective treats the LF as a linear token sequence. For complex questions, however, LF correctness depends on whether the generated sub-LFs satisfy the execution dependencies exposed by the DAG topology. Generating the whole LF in one step therefore forces the model to learn entity anchors, operators, and dependency composition simultaneously.

We decompose this objective using the deterministic source node structure of an LF. For any LF $L$, let $S_L=f(L)$ denote the set of Source Nodes extracted by the topological parser $f(\cdot)$. Since $S_L$ is fully determined by $L$, it is not an independent latent variable. For the event corresponding to a specific LF $L$, the chain rule gives:
\begin{equation}
    P(L \mid Q) = P(S_L \mid Q)P(L \mid Q, S_L), \quad S_L=f(L).
\end{equation}
We use this factorization as the basis of a two-stage generation process. The first stage identifies the source node set:
\begin{equation}
    \hat{S} = \operatorname*{argmax}_{S} p_\theta(S \mid Q),
\end{equation}
and the second stage constructs the complete LF conditioned on the question and the predicted source nodes:
\begin{equation}
    \hat{L} = \operatorname*{argmax}_{L} p_\theta(L \mid Q,\hat{S}).
\end{equation}
This decomposition separates the identification of initial semantic anchors from the construction of higher-level logical dependencies, reducing the burden of generating a complete nested LF as a single sequence.

For training, each dataset instance provides a question and its SPARQL query. Following \cite{hu2022logical}, we convert each SPARQL query into an equivalent S-expression LF. To make the entities in LFs semantically understandable to the LLM, we apply entity semanticization, e.g., replacing \texttt{m.06w2sn5} with \texttt{[Justin Bieber]}, and parse $L$ into $S_L=f(L)$. This produces two instruction tuning samples: one maps $Q$ to $S_L$ for LF Source Node Identification, and the other maps $(Q,S_L)$ to $L$ for LF Structure Construction. We mix samples from both stages and fine-tune a single LLM with unified instruction tuning~ \cite{wei2022finetuned} and LoRA~ \cite{hu2022lora}, enabling parameter sharing between the two subtasks. The prompt templates are provided in Appendix C.

During inference, we use cascade beam search. The model first generates candidate source node sets and then generates candidate LFs conditioned on each source node candidate. Each pair $(S,L)$ is ranked by the joint stage score:
\begin{equation}
    \operatorname{score}(L,S \mid Q)
    = \log p_\theta(S \mid Q) + \log p_\theta(L \mid Q,S).
\end{equation}
The top-ranked generated LFs form the candidate set $\widehat{\mathcal{L}}$, which is passed to the retrieval stage.

\subsection{DAG-Guided LF Retrieval}
The generated LF candidates in $\widehat{\mathcal{L}}$ may contain non-standard entity surface forms or incorrect relation names. We therefore ground them against $\mathcal{K}$ before execution. The retrieval stage contains a borrowed entity retrieval step and our topological relation retrieval step.

\subsubsection{Entity Retrieval} Following the entity retrieval practice \cite{luo2024chatkbqa,xu2025harnessing, feng2025rgr}, we first map entity mentions in $\widehat{\mathcal{L}}$ to KB entity IDs using the question entity map $E_q$, FACC1 candidate retrieval~ \cite{gabrilovich2013facc1}, and SimCSE similarity scoring~ \cite{gao2021simcse}. If any entity-grounded LF executes successfully, it is returned as $L^*$ directly. Otherwise, the highest-scoring entity-grounded candidates are retained as:
\begin{equation}
    \mathcal{L}_{ent} =
    \operatorname{EntityRetrieve}(\widehat{\mathcal{L}}, \mathcal{K}, E_q),
\end{equation}
where $\mathcal{L}_{ent}$ denotes candidate LFs whose entities have been grounded but whose relations may still require correction. The entity retrieval algorithm is provided in Appendix D.

\subsubsection{Topological Relation Retrieval} Existing SP-based retrieval methods often collect global multi-hop relation candidates around all question entities and enumerate relation combinations through Cartesian products~ \cite{luo2024chatkbqa,feng2025rgr,xu2025harnessing,bu2025kaede}. This global strategy introduces many invalid relation candidates, especially for dense entities and complex questions. DAG-KBQA instead grounds relations by traversing each candidate LF along its DAG topology:
\begin{equation}
    L^* = \operatorname{TopoRetrieve}(\mathcal{L}_{ent}, \mathcal{K}).
\end{equation}
For each entity-grounded LF $L_e\in\mathcal{L}_{ent}$, we parse it into $\mathcal{G}_{L_e}$ and process its nodes in a topological order $\pi=(v_1,\ldots,v_m)$. Let $\mathcal{V}_{\mathrm{rel}}$ and $\mathcal{V}_{\cap}$ denote relation-bearing nodes and intersection nodes, respectively. Each node $v$ maintains an anchor set $\mathcal{A}_v$, which denotes the entity set returned by the grounded sub-LF rooted at $v$ under the S-expression execution semantics. For an intersection node, no relation retrieval is performed. Its output is computed according to the \texttt{AND} semantics:
\begin{equation}
    \mathcal{A}_v =
    \bigcap_{u\in \operatorname{Pred}(v)} \mathcal{A}_u,
    \quad v\in\mathcal{V}_{\cap}.
\end{equation}
For a relation-bearing node $v\in\mathcal{V}_{\mathrm{rel}}$, we first form a retrieval anchor set $\mathcal{B}_v$:
\begin{equation}
    \mathcal{B}_v =
    \begin{cases}
    \{v.\operatorname{entity\_id}\}, & \text{if } v \text{ is a source node},\\
    \bigcup_{u\in \operatorname{Pred}(v)} \mathcal{A}_u, & \text{otherwise},
    \end{cases}.
\end{equation}
We then retrieve only one-hop relations that are factually connected to $\mathcal{B}_v$ in $\mathcal{K}$:
\begin{equation}
    \mathcal{R}_{nb}(v)=
    \operatorname{Get1HopRels}(v.\operatorname{op}, \mathcal{B}_v, \mathcal{K}),
    \quad v\in\mathcal{V}_{\mathrm{rel}},
\end{equation}
where $v.\operatorname{op}$ determines the retrieval direction according to the operator pattern defined in Appendix A. For compact notation, let $\operatorname{ExecNode}(v,r)$ denote the entity set returned by executing node $v$ over $\mathcal{K}$ after replacing its predicted relation with the candidate relation $r$ and using $\mathcal{B}_v$ as the input anchor set. We rank candidate relations by their SimCSE similarity to the relation predicted in $v$, and then select the first executable relation in the ranked list:
\begin{equation}
    \begin{aligned}
    &\mathcal{R}_{cand}(v)
    = \operatorname{TopK}_{r\in\mathcal{R}_{nb}(v)}
    \operatorname{sim}(v.\operatorname{rel}, r),\\
    &r_v^*
    = \operatorname{First}\{r\in\mathcal{R}_{cand}(v)\mid
    \operatorname{ExecNode}(v,r)\neq\emptyset\}.
    \end{aligned}
\end{equation}
After selecting $r_v^*$, the execution output $\operatorname{ExecNode}(v,r_v^*)$ becomes $\mathcal{A}_v$ and is passed to downstream nodes. This local grounding process filters invalid relations before they enter later logical operations, avoiding the combinatorial noise of global enumeration. The detailed relation retrieval algorithm is provided in Appendix E.

Once the fully grounded logical form $L^*$ is determined, following \cite{hu2022logical,luo2024chatkbqa}, it is converted into a final SPARQL query $q^*$ via a deterministic syntactic transformation $\tau(\cdot)$ and executed against the knowledge base $\mathcal{K}$ to obtain the final answer $A$:
\begin{equation}
    q^* = \tau(L^*), \qquad
    A = \operatorname{Exec}(q^*, \mathcal{K}).
\end{equation}

\section{Experiments}
We organize the experiments around four research questions \textbf{(RQs)}. \textbf{RQ1}: How does DAG-KBQA perform compared with representative IR-based and SP-based KBQA baselines? \textbf{RQ2}: How does each proposed component contribute to the final performance? \textbf{RQ3}: How effective is DAG-KBQA across different question-complexity dimensions? \textbf{RQ4}: How does DAG-KBQA perform in terms of efficiency?

\subsection{Experiment Setup}
\subsubsection{Datasets}
We evaluate DAG-KBQA on WebQSP \cite{yih2016value} and CWQ \cite{talmor2018web}, two Freebase-based KBQA benchmarks. WebQSP mainly covers single-entity and short-path reasoning, while CWQ contains more compositional questions involving multi-hop paths and complex constraints. Detailed dataset statistics are provided in Appendix F.

\subsubsection{Baselines}
We compare with representative KBQA methods from both Information Retrieval (IR) and Semantic Parsing (SP) paradigms, further separating non-LLM and LLM-based systems. Detailed baseline descriptions are provided in Appendix G.

\subsubsection{Evaluation metrics}
Following previous works \cite{luo2024chatkbqa,xu2025harnessing}, we report Hits@1, F1, and Accuracy (Acc). Hits@1 measures whether the top-ranked prediction contains at least one gold answer. F1 evaluates the set overlap between predicted and gold answers, balancing precision and recall. Acc is stricter and counts a prediction as correct only when the predicted answer set exactly matches the gold answer set.

\subsubsection{Implementation Details}
We instantiate DAG-KBQA with LLama-2-7B for WebQSP and LLama-2-13B \cite{touvron2023llama} for CWQ, and fine-tune both models with LoRA \cite{hu2022lora}. For both datasets, we search the training batch size in \{1, 2, 3, \textbf{4}\}, the learning rate in \{\textbf{5e-5}, 5e-4, 5e-3\}, and the beam size in \{1, 2, 5, \textbf{8}\}. The number of training epochs is selected from \{20, 25, 30, \textbf{35}, 40, 45, 50\} for WebQSP and \{4, 5, 6, \textbf{7}, 8, 9\} for CWQ. In retrieval, the top-$k$ candidate sizes for entities and relations are selected from \{5, 10, \textbf{50}, 100\} and \{5, \textbf{10}, 15\}, respectively. Final values are shown in bold. All experiments are conducted on an NVIDIA A800 GPU (80G), and all reported results are averaged over five independent runs with different random seeds. We also conduct statistical significance tests, with details provided in Appendix H.

\subsection{\textbf{RQ1}: Main Results}

\begin{table*}[t]
    \centering
    \begin{threeparttable}
    \setlength{\tabcolsep}{4.8pt}
    \begin{tabular}{lccccccc}
        \toprule
        \multirow{2}{*}{Method} & \multirow{2}{*}{LLM} & \multicolumn{3}{c}{WebQSP} & \multicolumn{3}{c}{CWQ} \\
        \cmidrule(lr){3-5} \cmidrule(lr){6-8}
         & & Hits@1 & F1 & Acc & Hits@1 & F1 & Acc\\
        \midrule
        \multicolumn{8}{c}{\textit{Non-LLM Information Retrieval}} \\
        \midrule
        NSM              & $\times$ & 74.3 & 67.4 & - & 48.8 & 44.0 & - \\
        Rigel            & $\times$ & 73.3 & -    & - & 48.7 & -    & - \\
        UniKGQA          & $\times$ & 77.2 & 72.2 & - & 51.2 & 49.0 & - \\
        \midrule
        \multicolumn{8}{c}{\textit{Non-LLM Semantic Parsing}} \\
        \midrule
        HGNet            & $\times$ & 76.9 & 76.6 & 70.7 & 68.9 & 68.5 & 57.8 \\
        TIARA            & $\times$ & 75.2 & 78.9 & -    & -    & -    & - \\
        \midrule
        \multicolumn{8}{c}{\textit{LLM-Based Information Retrieval}} \\
        \midrule
        RoG              & LLama-2-7B & 85.7 & 70.8 & - & 62.6 & 56.2 & - \\
        ToG              & GPT-4 & 82.6 & -    & - & 69.5 & -    & - \\
        FiDeLiS          & GPT-4 & 84.4 & 78.3 & - & 71.5 & 64.3 & - \\
        GNN-RAG       & LLama-2-7B & \underline{90.7} & 73.5 & - & 68.7 & 60.4 & - \\
        GCR              & GPT-4o-mini & \textbf{92.2} & 74.1 & - & 75.8 & 61.7 & - \\
        \midrule
        \multicolumn{8}{c}{\textit{LLM-Based Semantic Parsing}} \\
        \midrule
        ARG-KBQA         & GPT-3.5 & -    & 75.6 & -    & -    & -    & - \\
        Rule-KBQA        & LLama-3-8B & 84.1 & 81.9 & -    & 73.5 & 70.2 & - \\
        ChatKBQA         & LLama-2-7B/13B & 86.4 & 83.5 & 77.8 & 86.0 & 81.3 & 76.8 \\
        CoG              & LLama-3.1-8B & 83.3 & 78.0 & -    & 63.9 & 60.8 & - \\
        AMAR             & LLama-2-7B/13B & 87.0 & \underline{84.1} & \underline{78.4} & \underline{86.4} & \underline{82.0} & \underline{78.2} \\
        COD              & LLama-2-7B & 86.5 & 81.2 & -    & 77.4 & 65.7 & - \\
        \textbf{DAG-KBQA} (Ours) & LLama-2-7B/13B & 87.2$_{\pm 0.05}$ & \textbf{84.8}$_{\pm 0.11}$\textsuperscript{**} & \textbf{79.7}$_{\pm 0.06}$\textsuperscript{**} & \textbf{86.8}$_{\pm 0.05}$\textsuperscript{**} & \textbf{83.1}$_{\pm 0.05}$\textsuperscript{**} & \textbf{79.5}$_{\pm 0.07}$\textsuperscript{**} \\
        \bottomrule
    \end{tabular}
    \caption{Main results comparison on WebQSP and CWQ datasets. Results for all baselines are taken from their original papers. \textbf{Bold} indicates the best performance, and \underline{underline} indicates the second-best performance. Welch's two-sample $t$-test is performed on DAG-KBQA's leading metrics against the second-best method (AMAR), with ** indicating $p < 0.01$.}
    \label{tab:main_results}
    \end{threeparttable}
\end{table*}

Table~\ref{tab:main_results} shows that DAG-KBQA achieves the best F1 and Accuracy on both benchmarks. Compared with the strongest SP baseline AMAR, DAG-KBQA improves F1 by 0.7 points and Accuracy by 1.3 points on WebQSP, and improves F1 by 1.1 points and Accuracy by 1.3 points on CWQ. The larger F1 gain on CWQ suggests that DAG-KBQA has a stronger advantage when handling more complex questions.

Hits@1, F1, and Accuracy reflect different answer-quality requirements. Hits@1 only checks whether the top prediction contains at least one gold answer, so IR methods that retrieve or rank answer candidates can score highly even when the returned answer set is incomplete or noisy; this explains the strong WebQSP Hits@1 of GNN-RAG and GCR. In contrast, SP-based methods, including DAG-KBQA, retrieve answers by executing structured LF queries against the KB: a failed execution returns no answer, while a successful execution tends to return a relatively complete and precise answer set. This characteristic helps explain why SP-based methods generally exhibit lower Hits@1 but stronger F1 and Accuracy than IR-based methods. Notably, DAG-KBQA still achieves competitive Hits@1 on WebQSP (87.2) and obtains the best Hits@1 on CWQ (86.8), outperforming both IR-based and SP-based baselines.

\subsection{\textbf{RQ2}: Ablation Study}
Table~\ref{tab:ablation} evaluates the contribution of DAG-Guided LF Generation and Topological Relation Retrieval. We compare the full model with four variants: removing DAG-Guided LF Generation (w/o Gen), replacing Topological Relation Retrieval with global relation retrieval (w/ GlobalRet), removing Topological Relation Retrieval (w/o RelRet), and removing both DAG-Guided LF Generation and Topological Relation Retrieval (w/o All).

\begin{table}[t]
    \centering
    \begin{threeparttable}
    \setlength{\tabcolsep}{3pt}
    \begin{tabular}{lcccccc}
        \toprule
        \multirow{2}{*}{Variant} & \multicolumn{3}{c}{WebQSP} & \multicolumn{3}{c}{CWQ} \\
        \cmidrule(lr){2-4} \cmidrule(lr){5-7}
         & Hits@1 & F1 & Acc & Hits@1 & F1 & Acc \\
        \midrule
        \textbf{DAG-KBQA} & \textbf{87.2} & \textbf{84.8} & \textbf{79.7} & \textbf{86.8} & \textbf{83.1} & \textbf{79.5} \\
        w/o Gen & 85.7 & 83.2 & 78.1 & 85.7 & 81.5 & 77.9 \\
        w/ GlobalRet & 86.6 & 84.2 & 79.3 & 86.6 & 82.6 & 78.7 \\
        w/o RelRet & 84.6 & 82.3 & 77.7 & 83.5 & 80.2 & 76.6 \\
        w/o All & 83.5 & 81.1 & 76.3 & 82.4 & 78.8 & 75.3 \\
        \bottomrule
    \end{tabular}
    \caption{Ablation study on WebQSP and CWQ datasets.}
    \label{tab:ablation}
    \end{threeparttable}
\end{table}

\begin{figure*}[t]
    \centering
    \includegraphics[width=\textwidth]{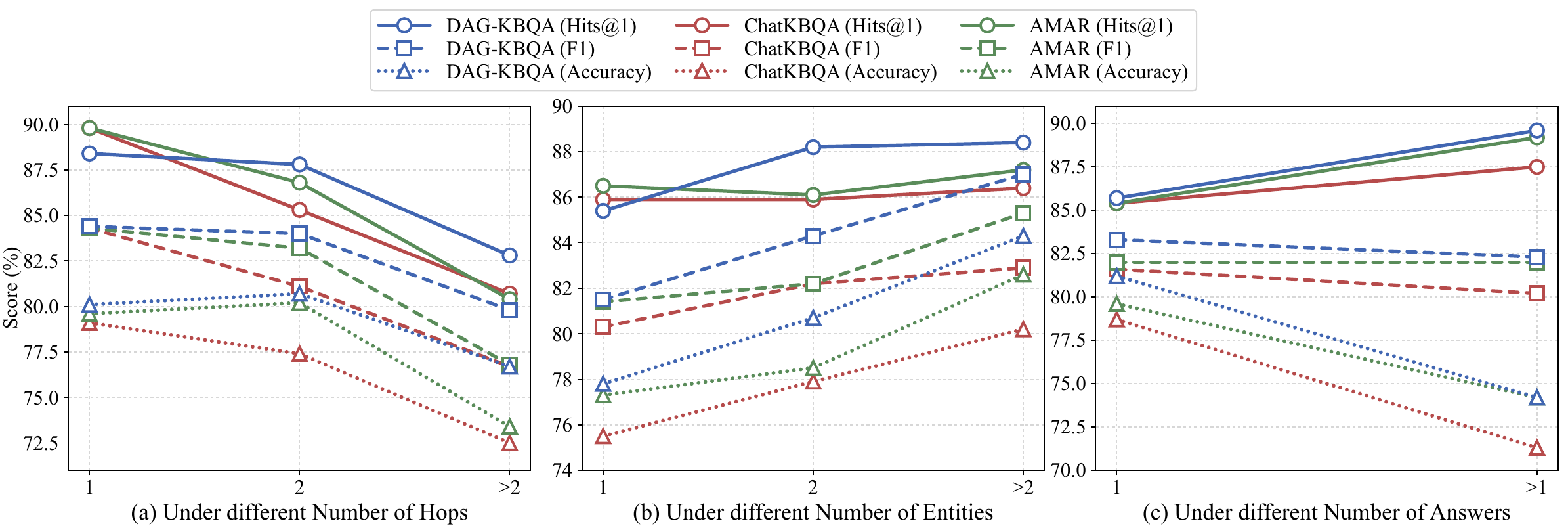}
    \caption{Fine-grained analysis on the CWQ dataset across three question complexity dimensions. Each panel jointly reports Hits@1, F1, and Accuracy under different numbers of reasoning hops, entities, and answers.}
    \label{fig:overall_analysis}
\end{figure*}

\begin{table*}[tb]
    \centering
    \begin{threeparttable}
    \setlength{\tabcolsep}{4pt}
    \begin{tabular}{lcccccc}
        \toprule
        \multirow{2}{*}{Method} & \multicolumn{3}{c}{WebQSP} & \multicolumn{3}{c}{CWQ} \\
        \cmidrule(lr){2-4} \cmidrule(lr){5-7}
         & Generation & Retrieval & Total & Generation & Retrieval & Total \\
        \midrule
        ChatKBQA  & \textbf{35m} (-) & 2h 00m (-) & 2h 35m (-) & \textbf{2h 36m} (-) & 5h 05m (-) & 7h 41m (-) \\
        AMAR      & 54m ($\uparrow$54\%) & 2h 33m ($\uparrow$28\%) & 3h 27m ($\uparrow$34\%) & 3h 09m ($\uparrow$21\%) & 4h 52m ($\downarrow$4\%) & 8h 01m ($\uparrow$4\%) \\
        \textbf{DAG-KBQA} & 1h 56m ($\uparrow$231\%) & \textbf{2m} ($\downarrow$\textbf{98\%}) & \textbf{1h 58m} ($\downarrow$\textbf{24\%}) & 6h 33m ($\uparrow$152\%) & \textbf{11m} ($\downarrow$\textbf{96\%}) & \textbf{6h 44m} ($\downarrow$\textbf{12\%}) \\
        \bottomrule
    \end{tabular}
    \caption{Efficiency comparison of logical form generation and retrieval on WebQSP and CWQ. Time-change percentages are computed relative to ChatKBQA.}
    \label{tab:time_efficiency}
    \end{threeparttable}
\end{table*}

Removing DAG-Guided LF Generation reduces the model to flat LF generation, causing F1 and Accuracy to drop by about 1.6 points on both datasets. This suggests that decomposing LF generation into source node identification and structure construction helps the model capture execution dependencies that are difficult to learn from a flat serialized LF alone. The retrieval-side variants further show the value of topology-constrained relation grounding. Replacing Topological Relation Retrieval with global relation retrieval leads to moderate degradation, while removing Topological Relation Retrieval causes the largest single-component drop, with F1 decreasing by 2.5 points on WebQSP and 2.9 points on CWQ. The w/o All variant gives the lowest results across all metrics, confirming that DAG-Guided LF Generation and Topological Relation Retrieval are complementary.

\subsection{\textbf{RQ3}: Fine-Grained Analysis}
Figure~\ref{fig:overall_analysis} evaluates DAG-KBQA on CWQ under three question-complexity dimensions. For questions with more than two hops, DAG-KBQA exceeds AMAR by about 2.4 points in Hits@1 and by more than 3 points in both F1 and Accuracy. For questions with more than two entities, DAG-KBQA improves Hits@1 by about 1.2 points and improves F1 and Accuracy by more than 1.5 points. These results indicate that topology-aware LF modeling and topology-constrained retrieval are useful when the LF must coordinate longer paths or multiple semantic anchors. Along the answer-count dimension, DAG-KBQA also performs better for both answer-count settings.

\subsection{\textbf{RQ4}: Efficiency Analysis}

\begin{table}[tb]
    \centering
    \begin{threeparttable}
    \setlength{\tabcolsep}{6pt}
    \begin{tabular}{lcccc}
        \toprule
        Method & Hits@1 & F1 & Acc & Retrieval \\
        \midrule
        \multicolumn{5}{c}{\textit{Dataset: WebQSP}} \\
        \midrule
        ChatKBQA  & 85.4 & 82.7 & 77.6 & 2h 00m (-) \\
        ChatKBQA$\dagger$ & \textbf{85.7} & \textbf{83.2} & \textbf{78.1} & \textbf{2m} ($\downarrow$\textbf{98\%}) \\
        \cmidrule(lr){1-5}
        AMAR      & 85.7 & 83.1 & 78.0 & 2h 33m (-) \\
        AMAR$\dagger$ & \textbf{85.9} & \textbf{83.3} & \textbf{78.2} & \textbf{2m} ($\downarrow$\textbf{99\%}) \\
        \midrule
        \multicolumn{5}{c}{\textit{Dataset: CWQ}} \\
        \midrule
        ChatKBQA  & 85.6 & 81.3 & 77.4 & 5h 05m (-) \\
        ChatKBQA$\dagger$ & \textbf{85.7} & \textbf{81.5} & \textbf{77.9} & \textbf{12m} ($\downarrow$\textbf{96\%}) \\
        \cmidrule(lr){1-5}
        AMAR      & \textbf{86.2} & 81.6 & 77.5 & 4h 52m (-) \\
        AMAR$\dagger$ & \textbf{86.2} & \textbf{81.8} & \textbf{77.8} & \textbf{11m} ($\downarrow$\textbf{96\%}) \\
        \bottomrule
    \end{tabular}
    \caption{Plug-and-play evaluation of DAG-Guided LF Retrieval. All results are reproduced under the same experimental environment. $\dagger$ denotes integration with the DAG-Guided LF Retrieval module.}
    \label{tab:plug_and_play}
    \end{threeparttable}
\end{table}

We evaluate efficiency on WebQSP and CWQ by measuring LF generation, retrieval stage, and total time. For fair comparison, all methods run on the same device with LLama-2-7B for WebQSP, LLama-2-13B for CWQ, and beam size 8. Table~\ref{tab:time_efficiency} shows that retrieval is the main efficiency bottleneck in existing SP-based KBQA pipelines. DAG-KBQA improves global relation retrieval by using DAG topology to constrain relation grounding, improving overall retrieval efficiency. Compared with ChatKBQA, DAG-KBQA reduces retrieval time from 2 hours to 2 minutes on WebQSP and from 5 hours 05 minutes to 11 minutes on CWQ, corresponding to reductions of 98\% and 96\%. Although two-stage cascade beam search increases generation time, retrieval savings offset this overhead, reducing full generation-and-retrieval time by 24\% on WebQSP and 12\% on CWQ. Appendix J provides a qualitative case study of Topological Relation Retrieval on a dense entity, where local topological constraints avoid the timeout caused by global relation retrieval.

DAG-Guided LF Retrieval serves as a standalone plug-and-play module for KBQA methods using S-expressions as the LF representation. To verify this, we integrate it into ChatKBQA and AMAR, as shown in Table~\ref{tab:plug_and_play}. After replacing original retrieval modules, retrieval time is reduced by 98\% for ChatKBQA and 99\% for AMAR on WebQSP, and by 96\% on CWQ, while Hits@1, F1, and Accuracy remain comparable or slightly improve. These results show the proposed retrieval module is transferable to existing S-expression-based KBQA methods and can substantially reduce retrieval cost without weakening answer quality.

\section{Conclusion}
This paper presents DAG-KBQA, a topology-aware semantic parsing framework that exploits LF execution dependencies for generation and retrieval. It decomposes LF generation into source node identification and structure construction while using LF topology to constrain relation retrieval. Experiments show that DAG-KBQA achieves state-of-the-art F1 and Accuracy. Its retrieval module can also serve as a plug-and-play component, reducing retrieval time from hours to minutes. These results demonstrate the effectiveness and efficiency of DAG-KBQA.

\section*{Acknowledgments}
This work was supported by the Yunnan Science and Technology Major Project under Grant No. 202602AD080003; the Xingdian Talent Support Program Industrial Innovation Talent Project of Yunnan under Grant No. yfgrc202422; the Science Foundation of Young and Middle-aged Academic and Technical Leaders of Yunnan under Grant No. 202205AC160040; the China Central Fund for Guiding Development of Local Science and Technology under Grant No. 202407AB110010; the Knowledge-driven Smart Energy Science and Technology Innovation Team of Yunnan Provincial Department of Education; the Scientific Research and Innovation Project of Postgraduate Students in the Academic Degree of Yunnan University under Grant No. KC262615012; and the Yunnan Key Laboratory of Digital Intelligence Supervision and Governance (Grant No. 202749CE340006).

\begingroup
\fontsize{10pt}{10pt}\selectfont
\bibliography{references}
\endgroup

\end{document}


\section{Appendix}

\section{A\quad S-expression Operators}
Table~\ref{tab:supp_operator_definitions} lists the S-expression operators used in the main paper. These operators are used as intermediate logical forms and are converted into executable SPARQL queries during KB execution. The direction column specifies how relation candidates are retrieved during Topological Relation Retrieval.

\section{B\quad DAG Topology Example}
This example illustrates how a DAG topology naturally emerges from an LF. Consider the question \textit{``Who did the voice of character Kovu?''} The dataset provides the following SPARQL query:

{\fontsize{7.5}{10}\selectfont
\begin{verbatim}
PREFIX ns: <http://rdf.freebase.com/ns/>
SELECT DISTINCT ?x
WHERE {
  FILTER (?x != ?c)
  FILTER (!isLiteral(?x) OR lang(?x) = ''
          OR langMatches(lang(?x), 'en'))
  ?c ns:film.film.starring ?k .
  ?k ns:film.performance.character ns:m.0bnznr .
  ?c ns:film.film.starring ?y .
  ?y ns:film.performance.actor ?x .
  ?y ns:film.performance.character ns:m.0bnznr .
}
\end{verbatim}
}

Translating it into an S-expression yields:

{\fontsize{7.5}{10}\selectfont
\begin{flalign*}
&\texttt{(JOIN (R [film.performance.actor])} & \\
&\quad \texttt{(AND (JOIN [film.performance.character] [Kovu])} & \\
&\quad\quad \texttt{(JOIN (R [film.film.starring])} & \\
&\quad\quad\quad \texttt{(JOIN [film.film.starring]} & \\
&\quad\quad\quad\quad \texttt{(JOIN [film.performance.character] [Kovu])))))} &
\end{flalign*}
}

\begin{table}[tb]
    \centering
    \begin{threeparttable}
    \begin{tabularx}{\columnwidth}{>{\raggedright\arraybackslash}p{0.31\columnwidth}cX}
        \toprule
        \textbf{Operator} & \textbf{Direction} & \textbf{Description} \\
        \midrule
        \texttt{JOIN $r$ $o$} & Incoming & Returns subjects $s$ with $(s, r, o)\in\mathcal{K}$. \\
        \texttt{JOIN (R $r$) $s$} & Outgoing & Returns objects $o$ with $(s, r, o)\in\mathcal{K}$. \\
        \texttt{AND $\mathcal{E}_1$ $\mathcal{E}_2$} & N/A & Intersects entity sets $\mathcal{E}_1$ and $\mathcal{E}_2$. \\
        \texttt{ARGMAX $\mathcal{E}$ $r$} & Outgoing & Selects entities in $\mathcal{E}$ with the maximum $r$ value. \\
        \texttt{ARGMIN $\mathcal{E}$ $r$} & Outgoing & Selects entities in $\mathcal{E}$ with the minimum $r$ value. \\
        \texttt{TC $\mathcal{E}$ $r$ $i$} & Outgoing & Applies temporal constraint $i$ through $r$ to $\mathcal{E}$. \\
        \texttt{GT $\mathcal{E}$ $r$ $i$} & Outgoing & Keeps entities in $\mathcal{E}$ whose $r$ values exceed $i$. \\
        \texttt{GE $\mathcal{E}$ $r$ $i$} & Outgoing & Keeps entities in $\mathcal{E}$ whose $r$ values are at least $i$. \\
        \texttt{LT $\mathcal{E}$ $r$ $i$} & Outgoing & Keeps entities in $\mathcal{E}$ whose $r$ values are less than $i$. \\
        \texttt{LE $\mathcal{E}$ $r$ $i$} & Outgoing & Keeps entities in $\mathcal{E}$ whose $r$ values are at most $i$. \\
        \bottomrule
    \end{tabularx}
    \caption{Definitions, descriptions, and retrieval directions of S-expression operators.}
    \label{tab:supp_operator_definitions}
    \end{threeparttable}
\end{table}

A naive post-order traversal of this nested S-expression would treat the two occurrences of \texttt{(JOIN [film.\allowbreak{}performance.\allowbreak{}character] [Kovu])} as independent source nodes. From the perspective of execution dependency, however, they correspond to the same source-node LF. We therefore represent them as a single node $\mathcal{E}_1$, whose output entity set can be used by multiple downstream nodes. The corresponding topological sequence is:

{\fontsize{7.5}{10}\selectfont
\begin{flalign*}
& \mathcal{E}_1 = \texttt{(JOIN [film.performance.character] [Kovu])} & \\
& \mathcal{E}_2 = \texttt{(JOIN [film.film.starring] } 
  \mathcal{E}_1\texttt{)} & \\
& \mathcal{E}_3 = \texttt{(JOIN (R [film.film.starring]) } 
  \mathcal{E}_2\texttt{)} & \\
& \mathcal{E}_4 = \texttt{(AND } \mathcal{E}_1 \; \mathcal{E}_3\texttt{)} & \\
& \texttt{answer} = \texttt{(JOIN (R [film.performance.actor]) } 
  \mathcal{E}_4\texttt{)} &
\end{flalign*}
}

Here $\mathcal{E}_1$ is the sole Source Node with in-degree zero and out-degree two, pointing to both $\mathcal{E}_2$ and $\mathcal{E}_4$. The topological properties of this DAG enable the complete LF to be parsed and executed in a single topological traversal.

\section{C\quad Prompt Templates}
The unified instruction tuning stage uses two task-specific prompts.

\begin{prompttemplate}{Prompt for LF Source Node Identification}
\textbf{Instruction:} 

You are a KBQA expert specializing in semantic parsing with Directed Acyclic Graphs (DAGs). Given a question, extract the set of all ``Source Nodes'' from the question.

\textbf{Input:}

\texttt{Question: \{question\}}
\end{prompttemplate}

\begin{prompttemplate}{Prompt for LF Structure Construction}
\textbf{Instruction:}

You are a KBQA expert specializing in semantic parsing with DAGs. Given the ``Question'' and its corresponding ``Source Nodes'', use the question context to infer the necessary logical structure, and progressively build upon and combine these ``Source Nodes'' to generate the final, complete Logical Form.

\textbf{Input:}

\texttt{Question: \{question\}}\\
\texttt{Source Nodes: \{source nodes\}}
\end{prompttemplate}

\section{D\quad Entity Retrieval Algorithm}
Algorithm~\ref{alg:supp_entity_retrieval} gives the entity retrieval procedure used before Topological Relation Retrieval. The procedure first grounds entity mentions in generated LFs and returns immediately if an executable LF is found. Otherwise, it keeps the best entity-grounded candidates for topological relation retrieval.

\begin{algorithm}[tb]
    \caption{Entity Retrieval}
    \label{alg:supp_entity_retrieval}
    \textbf{Input}: Generated candidate LFs $\widehat{\mathcal{L}}$, Knowledge Base $\mathcal{K}$, Question Entity Map $E_q$\\
    \textbf{Output}: Grounded Logical Form $L^*$ or entity-grounded candidate LFs $\mathcal{L}_{ent}$

    \begin{algorithmic}[1]
        \STATE Initialize $\mathcal{L}_{ent} \leftarrow \emptyset$.
        \FORALL{$L \in \widehat{\mathcal{L}}$}
            \STATE Extract entity mentions $\mathcal{M} = \{m_1, \dots, m_n\}$ from $L$.
            \STATE $\mathbb{C} \leftarrow \emptyset$.
            \FORALL{$m_i \in \mathcal{M}$}
                \IF{$m_i \in E_q\text{.keys()}$}
                    \STATE $C_i \leftarrow \{ E_q[m_i] \}$.
                \ELSE
                    \STATE $\mathcal{E}_{cand} \leftarrow \text{IndexRetrieve}(m_i, \text{FACC1})$.
                    \STATE $\mathcal{S}_i \leftarrow \{ (e, \text{SimCSE}(m_i, e)) \mid e \in \mathcal{E}_{cand} \}$.
                    \STATE $C_i \leftarrow \text{TopK}(\mathcal{S}_i)$.
                \ENDIF
                \STATE $\mathbb{C} \leftarrow \mathbb{C} \cup \{C_i\}$.
            \ENDFOR

            \STATE $\mathcal{L}_{perm} \leftarrow \{ \text{PermuteByEntity}(L, p) \mid p \in (C_1 \times \dots \times C_n) \}$.

            \FORALL{$L' \in \mathcal{L}_{perm}$}
                \IF {$\text{Execute}(L', \mathcal{K}) \neq \emptyset$}
                    \STATE $L^* \leftarrow L'$.
                    \STATE \textbf{return} $L^*$.
                \ENDIF
            \ENDFOR

            \STATE $p_{top} \leftarrow (C_1[1], C_2[1], \dots, C_n[1])$.
            \STATE $L_{ent} \leftarrow \text{PermuteByEntity}(L, p_{top})$.
            \STATE $\mathcal{L}_{ent}.\text{append}(L_{ent})$.
        \ENDFOR
        \STATE \textbf{return} $\mathcal{L}_{ent}$.
    \end{algorithmic}
\end{algorithm}

\section{E\quad Topological Relation Retrieval Algorithm}
Algorithm~\ref{alg:supp_relation_retrieval} gives the Topological Relation Retrieval procedure used after entity grounding. It processes each entity-grounded LF in topological order. Relation-bearing nodes are grounded under local executable constraints, while intersection nodes correspond to the \texttt{AND} operator and directly intersect predecessor outputs.

\begin{algorithm}[tb]
    \caption{Topological Relation Retrieval}
    \label{alg:supp_relation_retrieval}
    \textbf{Input}: Entity-grounded candidate LFs $\mathcal{L}_{ent}$, Knowledge Base $\mathcal{K}$\\
    \textbf{Output}: Grounded Logical Form $L^*$

    \begin{algorithmic}[1]
        \FORALL{$L_e \in \mathcal{L}_{ent}$}
            \STATE $(\mathcal{G}_{L_e}, \pi) \leftarrow \text{TopoParse}(L_e)$; $\textsc{valid} \leftarrow \text{true}$.
            \FORALL{$v \in \pi$}
                \IF {$v$ is an intersection node}
                    \STATE $\mathcal{A}_v \leftarrow \bigcap_{u \in \operatorname{Pred}(v)} \mathcal{A}_u$.
                    \IF {$\mathcal{A}_v=\emptyset$}
                        \STATE $\textsc{valid} \leftarrow \text{false}$; \textbf{break}
                    \ENDIF
                \ELSE
                    \IF {$v$ is Source Node}
                        \STATE $\mathcal{B}_v \leftarrow \{v.\text{entity\_id}\}$.
                    \ELSE
                        \STATE $\mathcal{B}_v \leftarrow \bigcup_{u \in \operatorname{Pred}(v)} \mathcal{A}_u$.
                    \ENDIF
                    \IF {$\mathcal{B}_v=\emptyset$}
                        \STATE $\textsc{valid} \leftarrow \text{false}$; \textbf{break}
                    \ENDIF
                    \STATE $\mathcal{R}_{nb}(v) \leftarrow \text{Get1HopRels}(v.\text{op}, \mathcal{B}_v, \mathcal{K})$.
                    \STATE $\mathcal{R}_{cand}(v) \leftarrow \text{TopK}(\{(r,\text{SimCSE}(v.\text{rel},r)) \mid r\in \mathcal{R}_{nb}(v)\})$; $\mathcal{A}_v \leftarrow \emptyset$.
                    \FORALL{$r \in \mathcal{R}_{cand}(v)$}
                        \STATE $\mathcal{A} \leftarrow \text{ExecuteNode}(v[r], \mathcal{B}_v, \mathcal{K})$.
                        \IF {$\mathcal{A}\neq\emptyset$}
                            \STATE $v.\text{rel} \leftarrow r$; $\mathcal{A}_v \leftarrow \mathcal{A}$; \textbf{break}.
                        \ENDIF
                    \ENDFOR
                    \IF {$\mathcal{A}_v=\emptyset$}
                        \STATE $\textsc{valid} \leftarrow \text{false}$; \textbf{break}
                    \ENDIF
                \ENDIF
            \ENDFOR
            \IF {$\textsc{valid}$ and $\mathcal{A}_{\operatorname{last}(\pi)}\neq\emptyset$}
                \STATE $L^* \leftarrow \text{Reconstruct}(L_e,\pi)$; \textbf{return} $L^*$.
            \ENDIF
        \ENDFOR
        \STATE \textbf{return} \text{None}.
    \end{algorithmic}
\end{algorithm}

\begin{table*}[tb]
    \centering
    \begin{threeparttable}
    \setlength{\tabcolsep}{6pt}
    \begin{tabular}{lllc ccc ccc cccc}
        \toprule
        \multirow{2}{*}{\textbf{Datasets}} & \multirow{2}{*}{\textbf{KB}} & \multirow{2}{*}{\textbf{Split}} & \multirow{2}{*}{\textbf{Count}} & \multicolumn{3}{c}{\textbf{Hop (\%)}} & \multicolumn{3}{c}{\textbf{Answers (\%)}} & \multicolumn{4}{c}{\textbf{Topic Entities (\%)}} \\
        \cmidrule(lr){5-7} \cmidrule(lr){8-10} \cmidrule(lr){11-14}
        & & & & 1 & 2 & >2 & 0 & 1 & >1 & 0 & 1 & 2 & >2 \\
        \midrule
        \multirow{2}{*}{WebQSP} & \multirow{2}{*}{Freebase} & Train & 3098 & 62.1 & 37.9 & 0 & 0.8 & 52.8 & 46.4 & 0.2 & 77.6 & 21.4 & 0.8 \\
        & & Test & 1639 & 63.8 & 36.2 & 0 & 0.7 & 50.5 & 48.8 & 0.4 & 78.0 & 21.0 & 0.6 \\
        \midrule
        \multirow{3}{*}{CWQ} & \multirow{3}{*}{Freebase} & Train & 27639 & 19.1 & 56.1 & 24.8 & 0.0 & 70.6 & 29.4 & 0.1 & 54.1 & 39.7 & 6.1 \\
        & & Valid & 3519 & 23.5 & 50.1 & 26.4 & 0.0 & 73.1 & 26.9 & 0.0 & 51.2 & 43.4 & 5.3 \\
        & & Test & 3531 & 21.5 & 55.3 & 23.2 & 0.0 & 74.3 & 25.7 & 0.0 & 52.0 & 41.2 & 6.9 \\
        \bottomrule
    \end{tabular}
    \caption{Detailed statistics of the WebQSP and CWQ datasets.}
    \label{tab:dataset_stats}
    \end{threeparttable}
\end{table*}

\section{F\quad Dataset Statistics}
Table~\ref{tab:dataset_stats} reports the detailed statistics of WebQSP and CWQ, including the distributions of hop counts, answer counts, and topic entity counts across different data splits.

\section{G\quad Baselines}
This section briefly summarizes the baselines used in the main comparison, grouped by KBQA paradigm and LLM usage.

\section{G.1\quad Non-LLM IR Methods}
\begin{itemize}
    \item \textbf{NSM}~\citep{he2021improving} improves multi-hop KBQA by using a teacher-student framework, where the teacher learns intermediate entity distributions through bidirectional reasoning to provide more reliable supervision for the student reasoner.

    \item \textbf{Rigel}~\citep{sen2021expanding} extends differentiable KG-based question answering to multi-entity questions by introducing an intersection operation that identifies shared entities across relation-following results.

    \item \textbf{UniKGQA}~\citep{jiang2023unikgqa} unifies retrieval and reasoning for multi-hop KGQA by combining PLM-based question-relation matching with matching-information propagation over directed KG edges.
\end{itemize}

\section{G.2\quad Non-LLM SP Methods}
\begin{itemize}
    \item \textbf{HGNet}~\citep{chen2022outlining} generates executable query graphs hierarchically by first decoding an abstract query graph to constrain the search space and then filling its slots with concrete KG instances.

    \item \textbf{TIARA}~\citep{Shu2022TIARAMR} improves logical-form generation with multi-grained retrieval over entities, exemplary logical forms, and schema items, together with constrained decoding to reduce generation errors.
\end{itemize}

\section{G.3\quad LLM-Based IR Methods}
\begin{itemize}
    \item \textbf{RoG}~\citep{luo2024reasoning} uses LLMs to generate relation-path plans grounded in KGs, retrieves valid reasoning paths following these plans, and performs faithful graph-based reasoning.

    \item \textbf{ToG}~\citep{sun2024think} treats the LLM as an interactive KG agent that iteratively explores promising entities and relations through beam search before producing reasoning results.

    \item \textbf{FiDeLiS}~\citep{sui2025fidelis} anchors LLM answers to verifiable KG reasoning steps by combining step-wise beam search, deductive scoring, and path-based retrieval augmentation.

    \item \textbf{GNN-RAG}~\citep{mavromatis2025gnn} first uses a GNN to retrieve answer candidates from dense KG subgraphs and then verbalizes shortest reasoning paths as RAG context for LLM-based answering.

    \item \textbf{GCR}~\citep{luo2025graphconstrained} constrains LLM decoding with KG-Trie, enabling the model to generate KG-grounded reasoning paths and reduce hallucination during graph-based reasoning.
\end{itemize}

\section{G.4\quad LLM-Based SP Methods}
\begin{itemize}
    \item \textbf{ARG-KBQA}~\citep{tian2024augmenting} augments LLM semantic parsing with question-related graph structures retrieved by an unsupervised multi-hop ranker, providing additional evidence for logical query generation.

    \item \textbf{Rule-KBQA}~\citep{zhang2025rule} guides complex logical-form construction with learned rules, combining rule induction, symbolic exploration, and LLM-based plausibility evaluation.

    \item \textbf{ChatKBQA}~\citep{luo2024chatkbqa} introduces a generate-then-retrieve framework that first fine-tunes LLMs to generate logical forms and then grounds entities and relations through unsupervised retrieval.

    \item \textbf{CoG}~\citep{zhao2025correcting} improves faithful semantic parsing by generating fact-aware logical queries and then correcting hallucinated entities or deficient paths with KG-based knowledge-path correction.

    \item \textbf{AMAR}~\citep{xu2025harnessing} retrieves entities, relations, and subgraphs as multi-aspect KG evidence, using self-alignment and relevance gating to reduce noise in LLM-based reasoning.

    \item \textbf{COD}~\citep{zhang2026enhancing} decomposes KBQA into LLM-free subgraph retrieval, parameter-free path reformulation, and lightweight LLM-based path verification to support structured reasoning over KBs.
\end{itemize}

\begin{table*}[tb]
    \centering
    \begin{threeparttable}
    \setlength{\tabcolsep}{8pt}
    \begin{tabular}{llcccc}
        \toprule
        \textbf{Datasets} & \textbf{Metrics} & \textbf{AMAR} & \textbf{DAG-KBQA} & \textbf{$t$-value} & \textbf{$p$-value} \\
        \midrule
        \multirow{3}{*}{WebQSP}
        & Hits@1 & $87.0{\pm}0.11$ & $87.22{\pm}0.045$\textsuperscript{**} & 4.14 & $<0.01$ \\
        & F1     & $84.1{\pm}0.13$ & $84.76{\pm}0.114$\textsuperscript{**} & 8.54 & $<0.01$ \\
        & Acc    & $78.4{\pm}0.09$ & $79.74{\pm}0.055$\textsuperscript{**} & 28.41 & $<0.01$ \\
        \midrule
        \multirow{3}{*}{CWQ}
        & Hits@1 & $86.4{\pm}0.11$ & $86.82{\pm}0.045$\textsuperscript{**} & 7.90 & $<0.01$ \\
        & F1     & $82.0{\pm}0.10$ & $83.12{\pm}0.045$\textsuperscript{**} & 22.84 & $<0.01$ \\
        & Acc    & $78.2{\pm}0.09$ & $79.50{\pm}0.071$\textsuperscript{**} & 25.36 & $<0.01$ \\
        \bottomrule
    \end{tabular}
    \caption{Welch's two-sample $t$-test results comparing DAG-KBQA with AMAR. \textsuperscript{**} indicates $p<0.01$.}
    \label{tab:statistical_significance}
    \end{threeparttable}
\end{table*}

\section{H\quad Statistical Significance Test}
Since our reproduced AMAR results differ from those reported in the original paper, we use the five-run means and standard deviations reported by AMAR as the comparison reference. We compare DAG-KBQA with AMAR using Welch's two-sample $t$-tests on each dataset and metric. As shown in Table~\ref{tab:statistical_significance}, all tested improvements are significant at $p<0.01$.

\section{I\quad Additional Experiments}

\section{I.1\quad Different Backbone Models}
We evaluate DAG-KBQA with LLama-2-7B/13B, Qwen2.5-7B/14B, and LLama-3.1-8B/8B. The first and second model sizes correspond to WebQSP and CWQ, respectively. Table~\ref{tab:backbone_models} reports the results for each dataset.

\begin{table}[tb]
    \centering
    \begin{threeparttable}
    \small
    \setlength{\tabcolsep}{3pt}
    \begin{tabular}{lcccccc}
        \toprule
        \multirow[c]{2}{*}{LLM Backbone} & \multicolumn{3}{c}{WebQSP} & \multicolumn{3}{c}{CWQ} \\
        \cmidrule(lr){2-4} \cmidrule(lr){5-7}
        & Hits@1 & F1 & Acc & Hits@1 & F1 & Acc \\
        \midrule
        LLama-2-7B/13B & \textbf{87.2} & 84.8 & 79.7 & \textbf{86.8} & \textbf{83.1} & \textbf{79.5} \\
        Qwen2.5-7B/14B & 86.8 & 84.1 & 79.1 & 86.6 & 82.8 & 78.9 \\
        LLama-3.1-8B/8B & \textbf{87.2} & \textbf{84.9} & \textbf{80.4} & 86.4 & 82.5 & 78.5 \\
        \bottomrule
    \end{tabular}
    \caption{DAG-KBQA with different LLM backbones.}
    \label{tab:backbone_models}
    \end{threeparttable}
\end{table}

On WebQSP, LLama-3.1-8B achieves the highest F1 and Accuracy, improving over LLama-2-7B by 0.1 and 0.7 points, respectively, while matching its Hits@1. On CWQ, LLama-2-13B achieves the best results, followed by Qwen2.5-14B across all three metrics. The F1 spread across backbones is 0.8 points on WebQSP and 0.6 points on CWQ. These results demonstrate that DAG-KBQA generalizes well across different LLM backbones.

\section{I.2\quad Error Propagation Analysis of Topological Relation Retrieval}
We analyze error propagation in Topological Relation Retrieval using 7,593 relation slots from 2,577 CWQ questions. For each question, we select the first LF in the generation beam that matches the gold LF skeleton and initial entity. We compare the standard retrieval cascade with gold upstream prefixes, obtained by replacing upstream relation assignments with gold relations and re-executing the upstream sub-LFs. Relation candidate recall at 10 (R@10) measures the fraction of slots whose top-10 candidates contain the gold relation. Using the same candidates, first-executable-relation accuracy (FE-Acc) and the wrong-but-executable relation rate (WBE) measure the fractions of slots whose first candidate yielding a non-empty result matches or differs from the gold relation, respectively. Both use all 7,593 slots as the denominator, including slots without an executable candidate.

\begin{table}[tb]
    \centering
    \begin{threeparttable}
    \setlength{\tabcolsep}{9pt}
    \begin{tabular}{lcc}
        \toprule
        Metric & Cascade & \shortstack{Gold upstream prefixes} \\
        \midrule
        R@10 & 86.5 & 88.4 \\
        FE-Acc & 82.7 & 84.2 \\
        WBE & 8.9 & 8.2 \\
        \bottomrule
    \end{tabular}
    \caption{Error propagation analysis of Topological Relation Retrieval on CWQ.}
    \label{tab:relation_error_propagation}
    \end{threeparttable}
\end{table}

As shown in Table~\ref{tab:relation_error_propagation}, gold upstream prefixes increase R@10 by 1.9 points and FE-Acc by 1.5 points, while reducing WBE by 0.7 points. These relatively small gaps indicate that relation errors do propagate, but their impact on relation retrieval is limited.

\section{J\quad Case Study}
\begin{table*}[tb]
    \centering
    \begin{threeparttable}
    \footnotesize
    \small
    \renewcommand{\arraystretch}{1.3}
    \begin{tabular}{l p{0.80\textwidth}}
        \toprule
        \multicolumn{2}{l}{\textbf{General Information}} \\
        \midrule
        \textbf{Question} & What happened at Benghazi? \\
        \textbf{Answer} & [Operation Dignity Battle, Battle of Benina Airport, First Battle of Benghazi, Second Battle of Benghazi, 2012 U.S. diplomatic missions attacks, 2012 Benghazi attack, 2013 Benghazi conflict]. \\
        \textbf{Ground Truth LF} & \texttt{(JOIN (R [location.location.events]) [Benghazi])} \\
        \textbf{Generated LF} & \texttt{(JOIN (R [time.event.locations]) [Benghazi])} \\
        \midrule
        \multicolumn{2}{l}{\textbf{Baseline: Global Relation Retrieval}} \\
        \midrule
        \textbf{Search Strategy} & \textbf{Global 2-hop Union.} The method attempts to retrieve the union of all 2-hop relations for the dense entity \texttt{Benghazi} to construct a global candidate pool. \\
        \textbf{Outcome} & \textbf{Failure (Timeout).} \newline
        \textit{Log: [Virtuoso iODBC Driver] CL066: Virtuoso Communications Link Failure (timeout).} \\
        \textbf{Executed Result} & \textbf{Emptyset $\emptyset$}. \\
        \midrule
        \multicolumn{2}{l}{\textbf{Ours: Topological Relation Retrieval}} \\
        \midrule
        \textbf{Step 1: Topology} & \textbf{Structure Parsing.} The LF is parsed into a single node. The operator is identified as \texttt{JOIN(R)}. \\
        \textbf{Step 2: Node 1} & \textbf{Local 1-hop Constrained Search.} \newline
        -- \textbf{Anchor:} \texttt{Benghazi} \newline
        -- \textbf{Direction:} Since the operator is \texttt{JOIN(R)}, retrieval is strictly limited to \textbf{Outgoing (OUT)} relations. \newline
        -- \textbf{Candidates:} 21 candidates found in 1-hop neighborhood. \newline
        \quad Rank 1: \texttt{location.location.events} (Sim Score: 0.8667) $\rightarrow$ Executed Results: 7. \newline
        \quad Rank 2: \texttt{location.location.people\_born\_here} (Sim Score: 0.6340) $\rightarrow$ Executed Results: 48. \newline
        \quad ... (Remaining candidates omitted) \\
        \textbf{Step 3: Selection} & \textbf{Execution Feedback.} Rank 1 is selected by combining semantic similarity with topological validity (non-empty execution result). \\
        \textbf{Step 4: Update} & \textbf{Final LF:} \texttt{(JOIN (R location.location.events) Benghazi)} \\
        \textbf{Executed Result} & [Operation Dignity Battle, Battle of Benina Airport, First Battle of Benghazi, Second Battle of Benghazi, 2012 U.S. diplomatic missions attacks, 2012 Benghazi attack, 2013 Benghazi conflict]. \\
        \bottomrule
    \end{tabular}
    \caption{Case study of relation retrieval on a dense entity. Global relation retrieval times out after broad two-hop expansion around \texttt{Benghazi}, whereas Topological Relation Retrieval restricts grounding to the local topological neighborhood and selects an executable relation. Entity IDs are replaced with natural language labels for clarity.}
    \label{tab:case_study}
    \end{threeparttable}
\end{table*}

We present this case study for the query \textit{"What happened at Benghazi?"} as a qualitative complement to the efficiency analysis in RQ4. The comparison starts from the same identified entity anchor and omits entity retrieval, so it focuses on relation retrieval. As shown in Table~\ref{tab:case_study}, \texttt{Benghazi} is a dense Freebase node. Global relation retrieval must expand a broad two-hop neighborhood around this entity, which produces an oversized candidate pool and times out before an executable LF can be obtained.

In contrast, Topological Relation Retrieval uses the generated LF topology as a retrieval constraint. Since the generated LF contains a single relation-bearing node with operator \texttt{JOIN(R)}, the method only inspects outgoing 1-hop relations from \texttt{Benghazi}, reducing the candidate pool to 21 relations. It then ranks candidates by semantic similarity and verifies executability through non-empty execution feedback, selecting \texttt{location.location.events} as the executable relation. This case shows that topology-constrained local grounding not only improves retrieval efficiency, but also alleviates dense-node relation retrieval failures caused by global relation enumeration.

\nocite{*}
\nobibliography{references}